\documentclass[letterpaper, 10 pt, conference]{ieeeconf}

\IEEEoverridecommandlockouts
\usepackage{placeins}
\usepackage{caption}
\usepackage[utf8]{inputenc}
\usepackage{graphicx}
\usepackage{cite}
\usepackage{amsmath}
\usepackage{amssymb}
\usepackage{booktabs}
\usepackage{longtable,tabularx}
\usepackage{float}
\usepackage{subcaption}

\title{\LARGE \bf How Much Diversity Is Enough? Behavioral Saturation in Reinforcement Learning for Driving Tasks}

\author{Yanki Evliyaoglu and Yildiray Yildiz
\thanks{Authors are with the Department of Mechanical Engineering, Bilkent University, Ankara, Turkey, 06800.}%
}

\begin{document}

\maketitle
\thispagestyle{empty}
\pagestyle{empty}

\begin{abstract}

Unsupervised skill discovery learns diverse behaviors without task rewards, but increasing the number of skills need not yield proportionate gains in behavioral diversity or task performance. We propose a post-training method for assessing behavioral redundancy and examining how behavioral diversity changes with skill-library size. Each rollout is summarized by a vector of driving descriptors, and differences between skills are measured using maximum mean discrepancy (MMD) between the distributions of these vectors. We group skills into behavioral families using average-linkage hierarchical clustering and a similarity threshold calculated from repeated comparisons between subsets of each skill’s rollouts. The number of families is therefore an output of the analysis rather than a predefined input. Across 80 independently trained DIAYN libraries in a simulated highway-merging scenario, the mean family count increases from 12.98 to 13.48 as library size increases from 24 to 32 skills, indicating diminishing growth in measured behavioral diversity. This pattern, termed behavioral saturation, persists when we vary the clustering threshold or use common normalization parameters and MMD kernel bandwidth across libraries. Descriptor choice affects the family counts and apparent onset of saturation. Retaining one representative skill from each family yields smaller libraries with high average task completion rates under hierarchical reinforcement learning, without modifying the retained skills. Separately, independently trained four-skill libraries achieve a mean task completion rate of 96.4\%, showing that a small skill library can suffice for the evaluated merging task.

\end{abstract}



\section{Introduction}
Autonomous driving problems often involve sparse rewards and long planning horizons, making efficient learning difficult for conventional reinforcement learning methods. Hierarchical reinforcement learning (HRL) addresses this
challenge by separating behavior selection from its execution.
A higher-level policy selects a lower-level controller,
which generates actions from the current observations
over multiple time steps before another controller is selected. Recent studies have successfully applied HRL to driving problems, including safety-aware decision making, trajectory planning, and lane-change management in mixed traffic \cite{gu2023safari,naveed2021trajectory}. Among these approaches, skill-based HRL has emerged as a particularly promising direction.

Unsupervised skill discovery allows low-level skills to be learned using intrinsic rewards rather than the reward function of the target task. A high-level policy can then learn to select and combine these skills to achieve the target objective. This separation also allows the skills to be reused for different objectives \cite{mao2024unsupervised,xin2023cost,gurses2024}.

The effectiveness of skill-based HRL depends on the skill library learned before the high-level policy is trained, since this library defines the actions available to the high-level policy. DIAYN (Diversity Is All You Need)~\cite{eysenbach2018} learns such a library by training $K$ skills so that a classifier called the discriminator can infer the active skill from the visited states. The number of skills $K$, however, must be fixed in advance, and the objective rewards skills for being distinguishable rather than for driving differently: two skills may be easy to tell apart while producing nearly the same driving behavior. For the high-level policy, such skills may enlarge its action space and increase training cost without providing proportionate gains in behavioral diversity. This raises two questions: how many of the $K$ learned skills are behaviorally distinct, and when does behavioral diversity begin to saturate as $K$ increases? 

Prior work has addressed skill redundancy through library refinement, incremental skill admission, and improved skill-discovery objectives. RE-Skill~\cite{qing2024reskill} clusters state or action features extracted from pretrained skills and distills a new policy from each cluster, with the number of clusters specified before clustering. Lee and Seo~\cite{lee2023shared} retain a newly learned skill when it increases state coverage and its successor features are sufficiently dissimilar from those of retained skills. Hilbert Unsupervised Skill Discovery~\cite{dave2025husd} uses \textit{maximum mean discrepancy} MMD between the joint distribution of states and skills and the product of their marginals to promote skill separability during learning. These studies establish methods for reducing redundancy or improving separability. We examine how the number of behavioral families varies across trained libraries of different sizes and evaluate downstream task performance when one representative per family is retained.

The contributions of this work are threefold. First, we develop a procedure for assessing behavioral redundancy in pretrained skill libraries. Each skill is represented by a distribution of \textit{trajectory based driving descriptors}, and differences between skills are measured using MMD~\cite{gretton2012mmd}. Average-linkage clustering uses a similarity threshold determined from variations in the rollouts of individual skills, allowing the number of behavioral families to emerge from the data rather than being specified in advance. Second, across 80 independently trained DIAYN libraries spanning eight nominal sizes, we quantify how behavioral family count changes with library size. We identify diminishing growth in the number of behavioral families in the evaluated highway-merging scenario and test whether this trend persists when we vary the clustering threshold, use common normalization parameters and MMD kernel bandwidth across libraries, or remove individual descriptor components. Third, we show that retaining one representative skill from each behavioral family yields smaller libraries with high average task completion rates, without modifying the retained skills. Separately, independently trained four-skill libraries achieve a mean driving task completion rate of 96.4\%, demonstrating that a small skill library can suffice, depending on the application.

\section{Problem Setting}

\begin{figure}[H]
\centering
\includegraphics[width=\columnwidth]{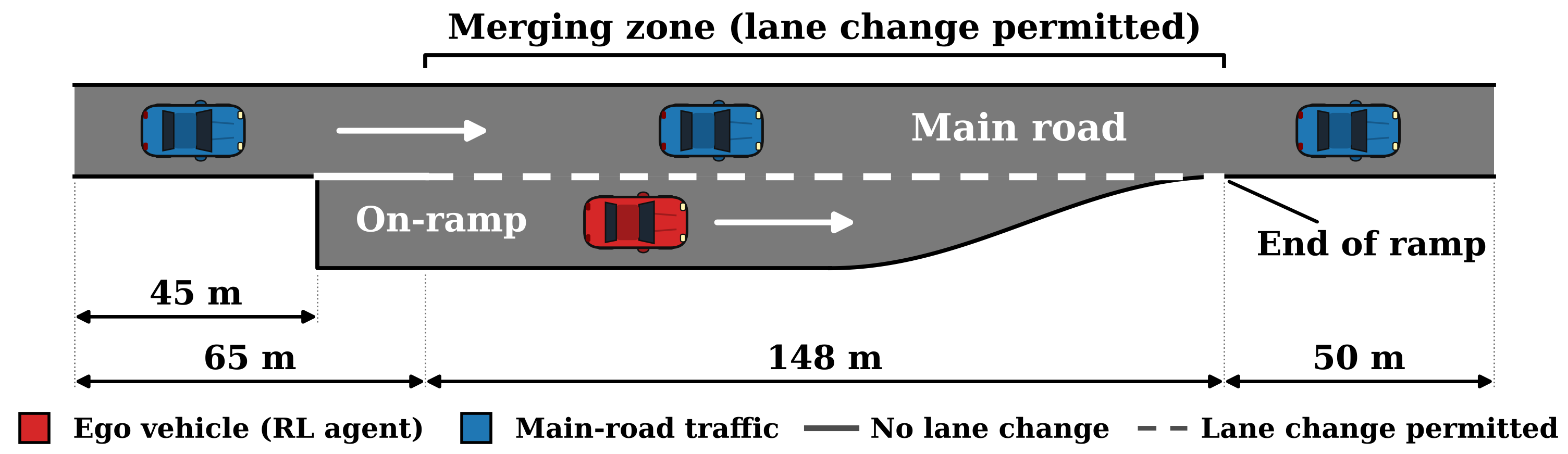}
\caption{Highway on-ramp merging scenario. The ego vehicle (red) starts on the acceleration ramp and must merge into the mainline lane while interacting with surrounding traffic.}
\label{fig:map}
\end{figure}

\subsection{Driving Scenario}
\label{sec:scenario}

We study highway merging in the SUMO traffic simulator. The controlled vehicle, called the ego vehicle, starts on an acceleration ramp and must join the main road while interacting with surrounding traffic (Fig.~\ref{fig:map}). An episode ends successfully when the ego vehicle reaches the end of the road segment. It ends in failure if the vehicle collides or reaches the end of the merging ramp without merging.

At the start of each episode, the positions and speeds of surrounding vehicles are randomly sampled. The mean speed is 9.01 meters per second. The entry-gap threshold is sampled from a normal distribution (mean 23.28 m, SD 1 m) and clipped to 20.28--26.28 m. These values are previously calculated from the NGSIM I-80 vehicle trajectory dataset, as reported in~\cite{gurses2024}.

Surrounding vehicles' driving policy consists of sampling from corresponding distributions to accelerate, decelerate and hard decelerate, conditioned on time-to-collision (TTC): At each simulation step, they first check whether TTC is smaller than 3 seconds or the gap from the vehicle in front is smaller than 3.9 meters. If either condition holds, they sample to hard decelerate. Otherwise, they decelerate if TTC is smaller than 5 seconds. If neither braking condition holds, they sample to accelerate when their speed is smaller than 9.01 meters per second and maintain speed otherwise. Sampling distributions are as in the following: To maintain speed, acceleration is sampled from a Laplace distribution with mean $0$ and variance $0.02$, then clipped to $[-0.25,0.25]$. For accelerating, braking, or braking hard, first, a nonnegative value $u$ is sampled from an exponential distribution with mean $0.75$. Then, acceleration values are chosen as $\min\{0.25+u,2\}$, $\max\{-0.25-u,-2\}$, and $\max\{-2-u,-4.5\}$, respectively, in meters per second squared. The selected sampling distribution parameters are based on those reported in~\cite{gurses2024}.

The ego agent's observation vector is given as
\begin{equation}
    s = [\,v_e,\; \boldsymbol{\ell},\; \delta_{\mathrm{merge}},\; d_{lb}, \Delta v_{lb}, d_{lf}, \Delta v_{lf},\; d_b, \Delta v_b, d_f, \Delta v_f\,],
    \label{eq:observations}
\end{equation}
where $v_e$ is the ego vehicle's speed, $\boldsymbol{\ell}$ is the lane number, and $\delta_{\mathrm{merge}}$ indicates whether or not merging is allowed. Each pair $(d,\Delta v)$ gives the distance and relative speed to the nearest vehicle in one of four positions: behind or ahead in the current lane ($b,f$), and behind or ahead in the adjacent lane ($lb,lf$). A positive $\Delta v$ means that the neighboring vehicle is faster than the ego vehicle.

If no vehicle is observed in a direction, the distance is set to
$d_{\max}=29.34$ meters and the relative speed is set to $0$.

Each skill controls the ego vehicle through two outputs: longitudinal acceleration and a lane-change probability, whose ranges define the continuous action space
\begin{equation}
    \mathcal{A}=[-4.5,\,4.5]\times[0,1],
    \label{eq:skill_action_space}
\end{equation}
where the first component is acceleration $a$ in meters per second squared and the second is the lane-change command $p_{\mathrm{lc}}$.

\subsection{Behavioral Distinctiveness and Descriptor Design}
\label{sec:descriptors}
We characterize each skill using a behavioral descriptor vector
extracted from its trajectories, given as
\begin{equation}
    \mathbf{d} = [\,\bar{v},\; \bar{a},\; \mathrm{TTC}_{10},\; c\,],
    \label{eq:descriptor}
\end{equation}
where $\bar{v}$ and $\bar{a}$ are the mean ego speed and mean commanded longitudinal acceleration over the rollout, respectively. The component $\mathrm{TTC}_{10}$ is the 10th percentile of the time-to-collision (TTC) samples collected over the rollout for the leading vehicle in the ego lane, meaning that approximately 10\% of the samples fall below this value. TTC is set to 6 seconds when the gap is not closing. $c=1$ if there is a collision or the ego vehicle reaches the end of the ramp without merging, and $c=0$ otherwise. The descriptor vector is the input to the diversity analysis based on maximum mean discrepancy (MMD) in Section~\ref{saturation}. Sensitivity to the choice of behavioral measures is evaluated in Section~\ref{sec:calibration_results}.

\section{Method}
\subsection{Unsupervised Skill Discovery and Training}
\label{2.1}

We use Diversity Is All You Need (DIAYN)~\cite{eysenbach2018} to learn a library of $K$ skills without a task-specific reward. A single policy $\pi_\theta(\mathbf{a}\mid s,z)$ represents these skills, where $\theta$ denotes its learned parameters and $z\in\{1,\ldots,K\}$ identifies the selected skill. The policy receives the observation $s$ defined in~\eqref{eq:observations} and the skill index $z$, and produces a distribution over action vectors $\mathbf{a}=(a,p_{\mathrm{lc}})\in\mathcal{A}$ in the continuous action space defined in~\eqref{eq:skill_action_space}. At the beginning of each training episode, a skill is sampled uniformly and its index remains fixed until the episode ends.

A classifier called the \textit{discriminator} learns to identify the selected skill from the visited observations. It receives the observation without the skill index, while the known index provides its training label. The discriminator's output $q_\phi(z\mid s)$ estimates the probability that the active skill is $z$ given observation $s$, where $\phi$ denotes its learned parameters. The discriminator is trained to minimize the negative log probability assigned to the known skill label, which we call the discriminator loss. $q_\phi(z\mid s)$ is used in the reward for skill training as
\begin{equation}
    r_z(s)=\log q_\phi(z\mid s)-\log p(z),
    \label{eq:diayn_reward}
\end{equation}
where $p(z)=1/K$ is the skill-selection probability. The skill policy and discriminator are updated throughout training. The reward in~\eqref{eq:diayn_reward} encourages skills to visit states from which their identities can be inferred.

We train libraries with $K\in\{4,8,12,16,20,24,28,32\}$, using ten independent training seeds for each size, yielding 80 libraries. With uniform skill selection, a fixed total episode budget provides fewer episodes per skill as $K$ increases. We therefore use a common stopping rule based on the stabilization of the discriminator loss: For each library, we compute the mean discriminator loss over the training updates within each episode and maintain an exponential moving average with a decay factor of 0.99. Every 200 episodes, we compare the current moving average with its value 1000 episodes earlier. We use $\log K$ as a reference loss for each library. This is the loss when the discriminator assigns equal probability to all $K$ skills, without distinguishing between them. We divide the absolute change in the moving-average loss by this reference so that the same stopping threshold can be used for all library sizes. After at least 2000 episodes, training stops when this normalized change is below 0.01 for three consecutive checks. The resulting skill policies are held fixed during the behavioral analysis in Section~\ref{saturation} and downstream task learning in Section~\ref{sec:hrl_configuration}.

\subsection{Behavioral Saturation Analysis}
\label{saturation}
The analysis proceeds in four steps. (i) Each skill in a library of $K$ skills is executed for $N=100$ rollouts, and the descriptor vector~\eqref{eq:descriptor} is computed for every rollout. Since the traffic is stochastic, each skill is thereby represented by a distribution of descriptor vectors. (ii) The behavioral difference between every pair of skills is measured by comparing these distributions with the \textit{maximum mean discrepancy} (MMD)~\cite{gretton2012mmd}. (iii) Skills are grouped into behavioral families using average-linkage hierarchical clustering, with a cutoff threshold based on within-skill rollout variability. (iv) The number of resulting families, $F(K)$, is compared across library sizes. 

The rollouts use randomly generated traffic scenarios and end under the conditions explained in Section~\ref{sec:scenario}. The same set of 100 rollout seeds is used for every skill. Within each library, we pool the descriptor vectors from all skills. For each component of these vectors, by defining $\mu_d$ and $s_d$ as the pooled mean and standard deviation, we normalize the component as

\begin{equation}
    \hat{x} = \frac{x-\mu_d}{s_d}.
    \label{eq:zscore}
\end{equation}

If a component is constant across all pooled samples, we set its normalized value to zero to avoid division by zero.

Given normalized descriptor vectors $X=\{x_i\}_{i=1}^{n}$ and $Y=\{y_j\}_{j=1}^{m}$ of two skills, MMD is estimated with the biased empirical estimator
\begin{equation}
\begin{aligned}
&\widehat{\mathrm{MMD}}^2(X,Y)
=
\frac{1}{n^2}\sum_{i=1}^{n}\sum_{j=1}^{n} k(x_i,x_j) \\
&\quad +
\frac{1}{m^2}\sum_{i=1}^{m}\sum_{j=1}^{m} k(y_i,y_j)
-
\frac{2}{nm}\sum_{i=1}^{n}\sum_{j=1}^{m} k(x_i,y_j),
\end{aligned}
\label{eq:mmd_empirical}
\end{equation}
where $k(\cdot,\cdot)$ is a kernel function. The final reported distance is computed as
\begin{equation}
    \mathrm{MMD}_{\mathrm{norm}}(X,Y)
    =
    \frac{\sqrt{\widehat{\mathrm{MMD}}^2(X,Y)}}{\sqrt{2}}.
    \label{eq:mmd_normalized}
\end{equation}
We use this normalized distance for all subsequent skill comparisons and clustering.

We employ the radial basis function (RBF) kernel
\begin{equation}
    k(x,y) = \exp\!\left(-\frac{\|x - y\|^2}{2\sigma^2}\right).
    \label{eq:rbf}
\end{equation}
The parameter $\sigma$ controls how quickly similarity decreases as behavioral descriptor vectors become farther apart. For each skill library, we randomly select up to 2000 normalized descriptor vectors and set $\sigma$ in~\eqref{eq:rbf} to the median of the nonzero Euclidean distances between all pairs of selected vectors.

Pairwise MMD is computed between skills, yielding a
$K \times K$ distance matrix, where $K$ is the number
of skills in the library. We group the skills using
average-linkage hierarchical clustering. Initially,
each skill forms a separate group. At each iteration,
the two groups with the smallest average pairwise MMD
between their members are combined into a single group.
The sequence of combinations is represented by a
dendrogram, a tree diagram whose joining heights
indicate the average MMD between the groups being
combined.

To obtain behavioral families, we stop combining groups
when the smallest average MMD between any two groups
exceeds a similarity threshold $\tau$. The remaining groups
are the behavioral families, and their number is
denoted by $F(K)$. Thus, $F(K)\leq K$.
An illustration of this procedure for an example skill library
is given later in the paper (see Fig.~\ref{fig:dendrogram}).

We determine the similarity threshold $\tau$ from differences between rollouts of the same skill. For each skill, we randomly divide its 100 descriptor vectors into two groups of 50 and compute the normalized MMD between the groups using~\eqref{eq:mmd_empirical}--\eqref{eq:mmd_normalized}. This gives one distance per skill, measuring how much its observed behavior varies between two sets of rollouts. We take the 90th percentile of these $K$ distances, denoted by $\mathit{within}_{90}$, and set the threshold as
\begin{equation}
    \tau = \lambda \times \mathit{within}_{90}, \quad \lambda = 2.5,
    \label{eq:tau_threshold}
\end{equation}
Here, $\lambda$ sets how large a difference between skills is allowed relative to the variation observed within the same skill (We provide a sensitivity analysis for $\lambda$ later). To reduce dependence on a single random division, we repeat the division and threshold calculation 100 times. We use the same descriptor data throughout, keeping the normalization, RBF kernel parameter $\sigma$, between-skill MMD matrix, and dendrogram fixed. Each repetition gives a threshold, which we use to cut the dendrogram and count the behavioral families. We average these 100 counts to obtain the family-count estimate for that library. For each $K$, we then report the mean and standard error across ten independently trained libraries.

We assess behavioral saturation by examining how the library-averaged family count changes with $K$. The construction of compact libraries for downstream tasks is described in Section~\ref{sec:hrl_configuration}.

\subsection{Task Learning and Evaluation}
\label{sec:hrl_configuration}
\label{3.2}

We evaluate the learned skills on the highway-merging task in Section~\ref{sec:scenario} using a hierarchical reinforcement learning (HRL) agent that selects a skill from the learned library. For comparison, we include a baseline reinforcement learning agent that selects driving actions directly. Both agents receive the observation in~\eqref{eq:observations} use a Deep Q-Network (DQN) to select actions that maximize cumulative task reward.

The baseline agent selects one of six actions at every simulation step: Each action specifies an acceleration $a$ and a lane-change probability $p_{\mathrm{lc}}$. For each acceleration or deceleration action, a nonnegative random variable $u$ is sampled from an exponential distribution with mean $0.75$. The actions are given as
\begin{itemize}
    \item[] \textit{Maintain}: $a$ is sampled from a Laplace distribution with mean $0$ and variance $0.02$, then clipped to $[-0.25,0.25]$, and $p_{\mathrm{lc}}=0$.
    \item[] \textit{Accelerate}:
    $a=\min\{0.25+u,2\}$ and $p_{\mathrm{lc}}=0$.
    \item[] \textit{Decelerate}:
    $a=\max\{-0.25-u,-2\}$ and $p_{\mathrm{lc}}=0$.
    \item[] \textit{Hard-Accelerate}:
    $a=\min\{2+u,3\}$ and $p_{\mathrm{lc}}=0$.
    \item[] \textit{Hard-Decelerate}:
    $a=\max\{-2-u,-4.5\}$ and $p_{\mathrm{lc}}=0$.
    \item[] \textit{Merge}: $a=0$ and $p_{\mathrm{lc}}=1$,
    requesting a lane change into the mainline lane
    when merging is permitted.
\end{itemize}

The HRL agent uses skills as high-level actions, which are trained in the traffic scenario given in Section~\ref{sec:scenario}, using the procedure given in Section~\ref{2.1}. Each selected skill remains active for up to 16 environment steps. The HRL agent's reward is given as
\begin{equation}
    r_t = w_c\,c_t + h_t + m_t + n_t,
    \label{eq:task_reward}
\end{equation}
where $c_t=-1$ if the ego vehicle collides or reaches the
end of the ramp without merging and $0$ otherwise, with
$w_c=1000$. The following-distance term $h_t$ penalizes gaps $d_f$ below the reference distance $d_{\mathrm{nom}}=23.28$ meters. The penalty is $-1$ when the gap is at or below $d_{\mathrm{close}}=3.9$ meters:
\begin{equation}
    h_t =
    \begin{cases}
        -1, & d_f < d_{\mathrm{close}},\\
        \dfrac{d_f-d_{\mathrm{nom}}}
        {d_{\mathrm{nom}}-d_{\mathrm{close}}},
        & d_{\mathrm{close}} \le d_f < d_{\mathrm{nom}},\\
        0, & \text{otherwise}.
    \end{cases}
\end{equation}
\begin{samepage}
The speed term $m_t$ penalizes deviation from the reference speed $v_{\mathrm{nom}}=9.01$ meters per second, with an upper speed limit of $v_{\max}=29.16$ meters per second:
\begin{equation}
    m_t =
    \begin{cases}
        (v_e-v_{\mathrm{nom}})/v_{\mathrm{nom}},
        & v_e \le v_{\mathrm{nom}},\\
        (v_{\mathrm{nom}}-v_e)/(v_{\max}-v_{\mathrm{nom}}),
        & \text{otherwise}.
    \end{cases}
\end{equation}
\end{samepage}
\begin{samepage}
The ramp penalty is $n_t=-1$ while the ego vehicle remains on the ramp and $0$ otherwise, encouraging it to complete the merge. The reference speed and distance are the same values used to generate the surrounding traffic.\par
\end{samepage}

To evaluate the effect of behavioral redundancy, we consider two HRL configurations: HRL-all and HRL-representative. In HRL-all, the DQN agent uses all $K$ skills in the library as its action space. HRL-representative instead uses one existing skill from each behavioral family as a high-level action. To form these families, we use the mean of the 100 thresholds calculated in Section~\ref{saturation} with the threshold multiplier $\lambda=2.5$ in~\eqref{eq:tau_threshold}. For each library, we cluster skills using this mean threshold, the same MMD distance matrix, and average-linkage clustering. We retain the medoid of each family, defined as the skill with the smallest average maximum mean discrepancy (MMD) to the other family members. The agent then uses these retained skills as its high-level actions.

Unlike skill discovery, where training stops when the discriminator loss stabilizes, task learning uses a fixed training budget. We use a nominal budget of 500,000 environment steps for each agent. For the baseline, this corresponds to 500,000 direct environment interactions. The HRL agent, on the other hand, makes $500{,}000/16=31{,}250$ high-level decisions, each executing a skill for up to 16 environment steps.

\section{Results}
\label{results}
We first illustrate the clustering procedure described in Section~\ref{saturation}, using skills trained in the traffic scenario described in Section~\ref{sec:scenario}. We then examine behavioral saturation and its sensitivity to the clustering threshold and the choice of behavioral measures in the descriptor vector defined in Section~\ref{sec:descriptors}. Finally, we evaluate reinforcement learning performance when skills are used as actions of a hierarchical reinforcement learning (HRL) agent.
\subsection{Behavioral Families and Saturation}

\begin{figure}[H]
\centering
\includegraphics[width=\columnwidth]{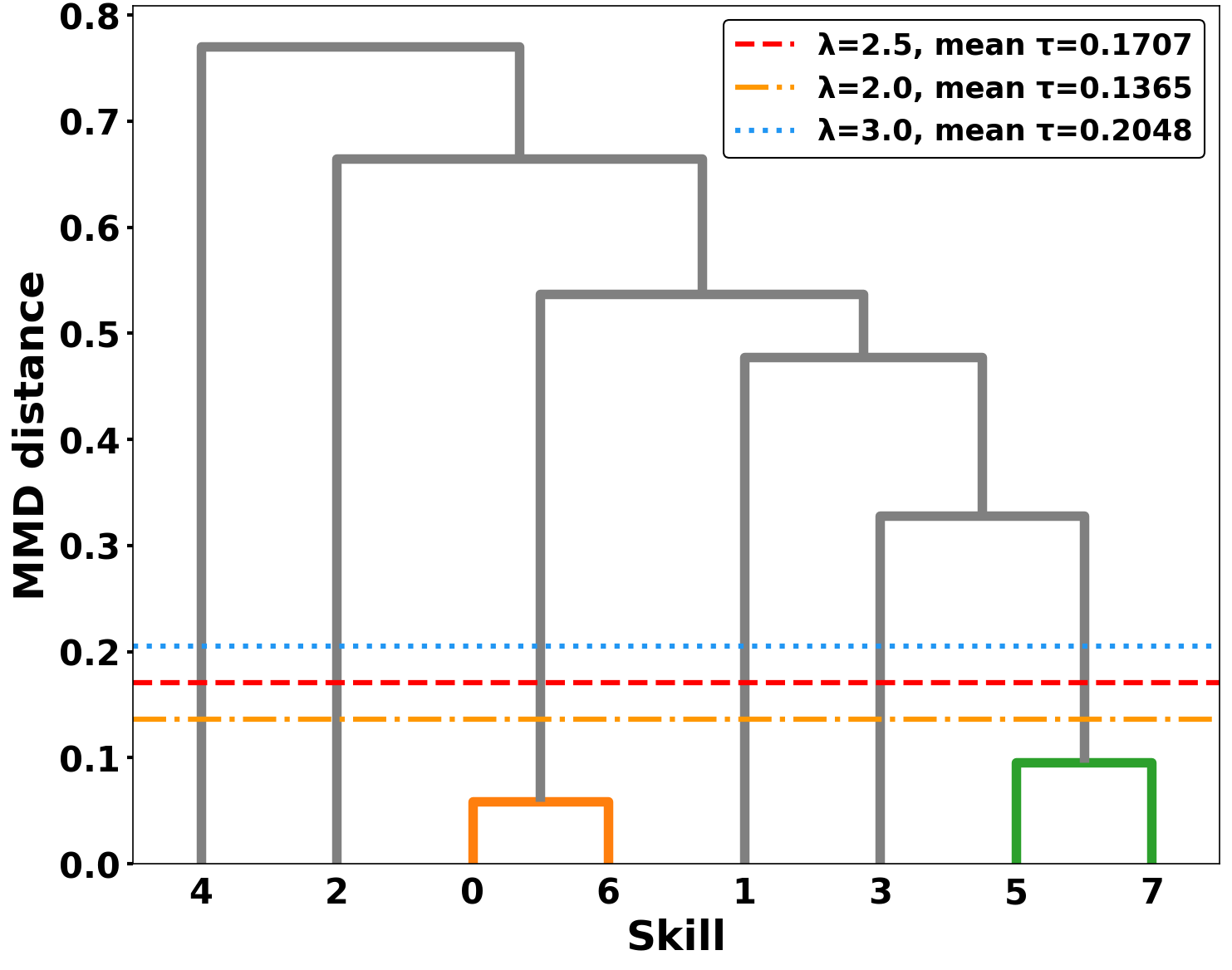}
\caption{Maximum mean discrepancy (MMD) dendrogram for an example library with $K=8$ skills. The dashed red line shows the mean of the 100 thresholds calculated from random divisions of rollout data using the threshold multiplier $\lambda=2.5$ in~\eqref{eq:tau_threshold}. The dash-dot orange and dotted blue lines show the corresponding mean thresholds at $\lambda=2.0$ and $\lambda=3.0$.}
\label{fig:dendrogram}
\end{figure}

Fig.~\ref{fig:dendrogram} illustrates the clustering procedure for a library with 8 skills. The mean family count is 6.02 at the reference threshold multiplier \(\lambda=2.5\), compared with 6.19 and 5.95 at \(\lambda=2.0\) and \(3.0\), respectively.

\begin{figure}[H]
\centering
\includegraphics[width=\columnwidth]{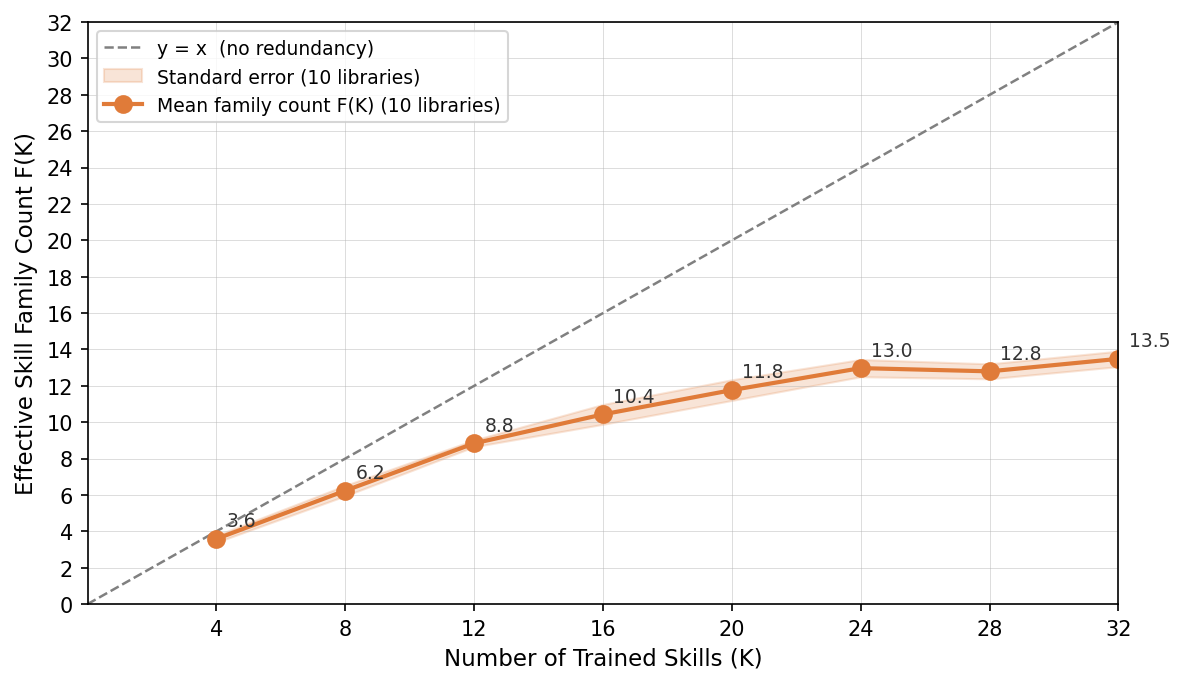}
\caption{Mean behavioral family count as the number of skills $K$ in a library increases, using the threshold multiplier $\lambda=2.5$. Each point averages ten independently trained libraries of the same size. Shaded regions show the standard error of the mean. The dashed line marks zero behavioral redundancy ($F(K)=K$), with one family per skill.}
\label{fig:fk_saturation}
\end{figure}

Fig.~\ref{fig:fk_saturation} shows mean family counts and standard errors across ten independently trained libraries per size at \(\lambda=2.5\). Increasing \(K\) from 4 to 8 adds approximately 2.65 families, whereas increasing it from 24 to 32 adds only about 0.5. The count remains close to thirteen over the latter range, indicating diminishing growth under the selected descriptors and clustering threshold.

\newpage

Table~\ref{tab:diayn_training} reports the episode numbers at which skill training stops. Training ends when the normalized change in discriminator loss remains below the stopping threshold for three consecutive checks, as described in Section~\ref{2.1}. The table shows the mean and standard error over ten independent training runs for each library size $K$. Larger libraries generally require more training episodes, with the mean increasing from 6,440 at $K=4$ to 9,240 at $K=28$ and reaching 9,120 at $K=32$. The fluctuations at larger $K$ lie within the seed-to-seed variability. The additional training effort contrasts with the diminishing diversity gains demonstrated in Fig.~\ref{fig:fk_saturation}.

\begin{table}[H]
\centering
\caption{Number of episodes used for skill training (mean $\pm$ standard error of the mean over ten independent training runs per $K$).}
\label{tab:diayn_training}
\begin{tabular}{cc}
\toprule
\textbf{Skills ($K$)} & \textbf{Training episodes} \\
\midrule
4  & $6440 \pm 402$ \\
8  & $6880 \pm 367$ \\
12 & $7840 \pm 521$ \\
16 & $8380 \pm 330$ \\
20 & $9140 \pm 617$ \\
24 & $8700 \pm 460$ \\
28 & $9240 \pm 411$ \\
32 & $9120 \pm 364$ \\
\bottomrule
\end{tabular}
\end{table}

\subsection{Sensitivity Analyses}
\label{sec:calibration_results}

We examine whether the saturation trend depends on how skills are compared and clustered. We test three choices. First, we vary the threshold~\eqref{eq:tau_threshold} used to group skills into families. Second, we compare analyzing each library using its own reference data with using shared reference data across all libraries. Third, we perform a descriptor ablation: we remove one of the four behavioral measures in~\eqref{eq:descriptor} at a time to examine its contribution.

In each test, we repeat the random division of rollout data, threshold calculation, and family counting 100 times, as described in Section~\ref{saturation}. The descriptor values and distances between skills remain fixed during these repetitions.

\paragraph{Threshold-multiplier sensitivity.}
We test whether the saturation trend changes when we change the threshold used to form skill families. We consider eight library sizes, $K\in\{4,8,12,16,20,24,28,32\}$, where $K$ is the number of skills in a library. Each size is trained independently ten times, giving 80 libraries in total.

The multiplier $\lambda$ in~\eqref{eq:tau_threshold} adjusts the similarity threshold. Larger values allow greater behavioral differences within a family and therefore produce fewer families. We vary $\lambda$ from 2.0 to 3.0 in steps of 0.1. For each value, we repeat the random division of each skill's rollout data, threshold calculation, and family counting 100 times, following Section~\ref{saturation}. We first average the resulting family counts for each library, then average across the ten independently trained libraries of each size. The rollout data and MMD distances remain unchanged, and no skills are retrained.

\begin{figure}[H]
\centering
\includegraphics[width=\columnwidth]{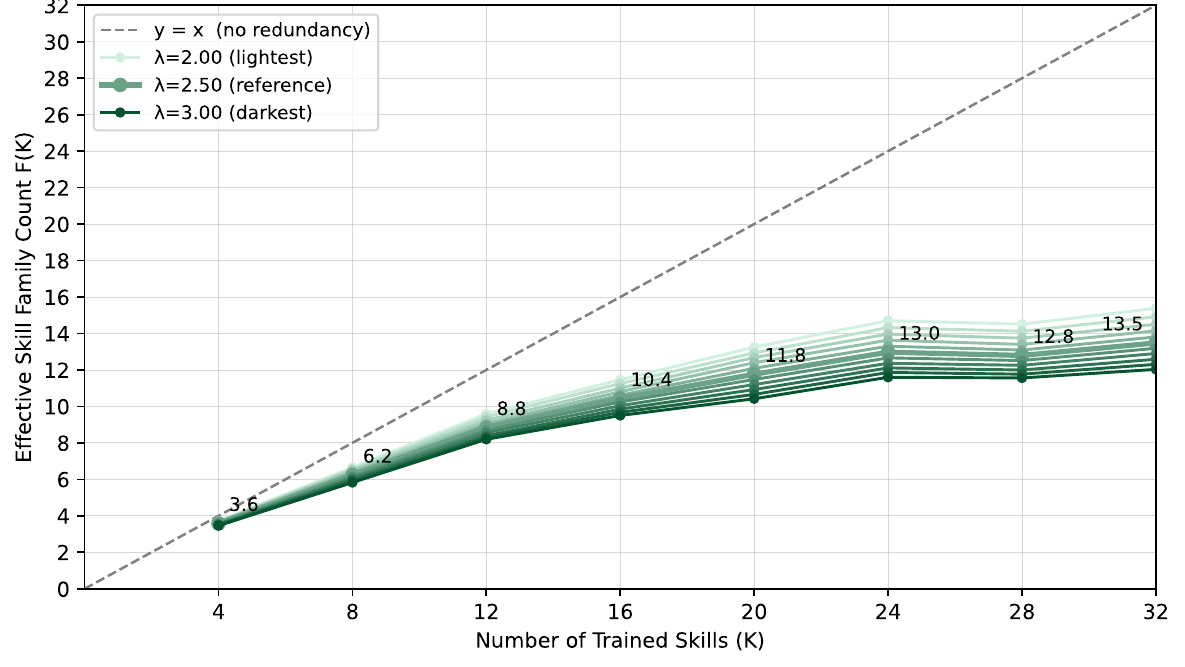}
\caption{Sensitivity of the mean behavioral family count $F(K)$ to the clustering threshold multiplier $\lambda$ over $[2,3]$. For each multiplier, family counts are calculated at 100 thresholds obtained from random divisions of rollout data, as described in Section~\ref{saturation}. Counts are averaged first within each library and then across ten independently trained libraries per $K$, for $K\in\{4,8,12,16,20,24,28,32\}$.}
\label{fig:lambda_sensitivity}
\end{figure}

Fig.~\ref{fig:lambda_sensitivity} shows the results. Larger $\lambda$ groups a larger number of skills into a skill family, so the mean family count at
$K=24$ skills drops from 14.7 at $\lambda=2.0$ to 11.6 at $\lambda=3.0$.
However, for every $\lambda$, increasing $K$ from 4 to 8 adds at
least 2.3 families on average, whereas increasing it from 20 to 24
adds at most 1.5. Over $K=24$--$32$, the increase remains below 0.7 families for every evaluated multiplier. The diminishing-returns trend therefore persists across all evaluated multipliers rather than only at the reference choice of $\lambda=2.5$, although absolute family counts depend on the clustering resolution.

\paragraph{Analysis using a common reference.}
We test whether the saturation trend persists when all libraries are compared using a common reference. Each rollout is represented by a vector of the four behavioral measures in~\eqref{eq:descriptor}. We sample 400 such vectors from each of the 80 libraries, giving 32,000 vectors in total. For each measure, we calculate a shared mean and standard deviation from these vectors and use them to normalize all libraries as in~\eqref{eq:zscore}.

We calculate a shared value of the radial basis function (RBF) kernel parameter $\sigma$ in~\eqref{eq:rbf} using 2,000 normalized vectors from this common reference, following the selection rule in Section~\ref{saturation}. Using the shared normalization values and $\sigma$, we recalculate the maximum mean discrepancy (MMD) distances between skills and between rollout groups of the same skill. We then cluster the skills again.

For each skill, we measure the behavioral difference between two groups of its rollouts, as described in Section~\ref{saturation}. A library with more skills provides more such measurements. We weight each measurement by $1/K$ so that all libraries have equal influence on the shared threshold.

We run two tests. In the first, we calculate a separate threshold for each library using~\eqref{eq:tau_threshold}. In the second, we calculate one shared threshold for all libraries. To obtain this shared threshold, we combine the measurements from all libraries in each repetition and calculate their weighted 90th percentile, $\mathit{within}_{90,\mathrm{common}}$. The shared threshold is
\begin{equation}
    \tau_{\mathrm{common}}
    = \lambda \times \mathit{within}_{90,\mathrm{common}},
    \quad \lambda = 2.5,
    \label{eq:common_tau_threshold}
\end{equation}
For each of the 100 random divisions, these thresholds are recalculated using the existing rollout data. No skills are retrained.

\begin{figure}[!t]
\centering
\includegraphics[width=\columnwidth]{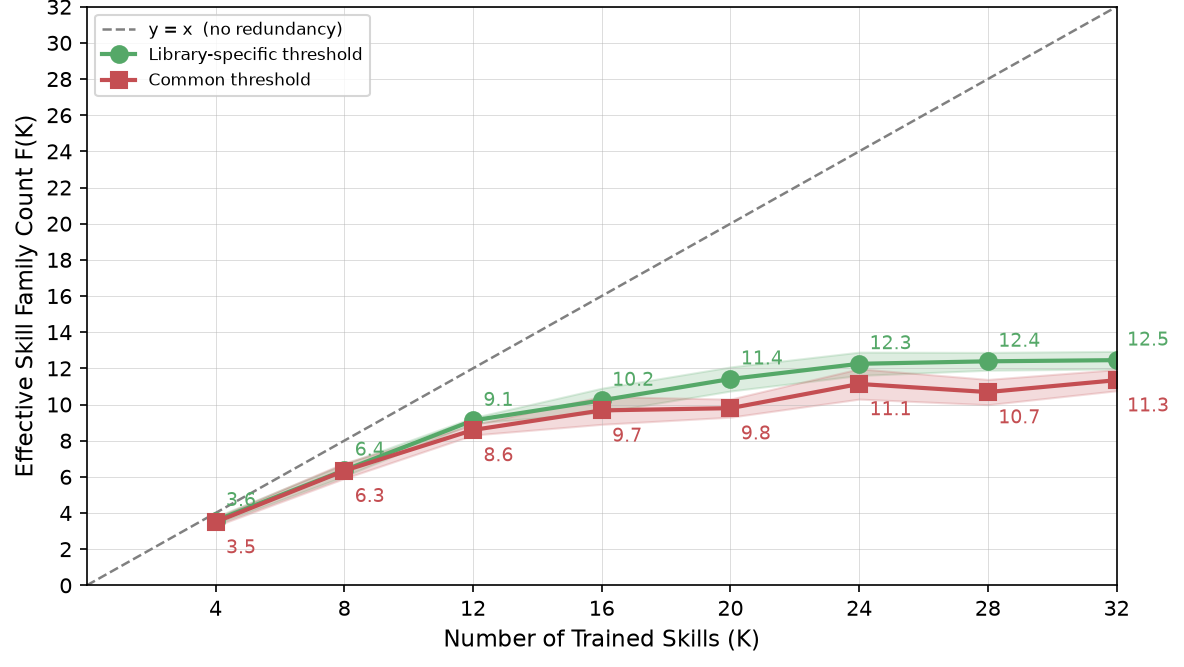}
\caption{Sensitivity of behavioral saturation to using common reference data. Both curves use a common z-score normalization and
RBF kernel parameter $\sigma$ across all 80 libraries. Thresholds are either
library-specific or common to all libraries within each split
repetition, with $\lambda=2.5$. Family counts are averaged over 100 random divisions of rollout data per library, as described in Section~\ref{saturation}. Curves show means
across ten independently trained libraries per $K$. Shaded regions
indicate the standard error of these means. The dashed line
corresponds to no behavioral redundancy, $F(K)=K$.}
\label{fig:common_calibration}
\end{figure}

\noindent\begin{minipage}[t]{\columnwidth}
With common normalization values and $\sigma$ but library-specific thresholds, the mean family counts at $K=24,28,32$ are 12.25, 12.39, and 12.45, respectively. Applying a common threshold as well yields 11.14, 10.69, and 11.35 families (see Fig.~\ref{fig:common_calibration}). Together with the main analysis in Fig.~\ref{fig:fk_saturation}, these results show limited growth beyond $K=24$, demonstrating that the saturation trend persists under different design and analysis parameters.
\end{minipage}

\paragraph{Descriptor ablation.}
We examine the contribution of each behavioral measure in~\eqref{eq:descriptor} by removing one measure at a time. Using the remaining three measures, we recalculate the normalization values, the RBF kernel parameter $\sigma$, and the maximum mean discrepancy (MMD) distances between skills, following Section~\ref{saturation}. We then cluster the skills again.

For each random division of the rollout data, we calculate the threshold using all four measures and the threshold multiplier $\lambda=2.5$, as in~\eqref{eq:tau_threshold}. We use this same threshold for the full descriptor and each version with one measure removed. We repeat this process 100 times and calculate the mean family count for each version. The analysis uses ten independently trained libraries for each of the eight library sizes, giving 80 libraries in total.

\begin{figure}[H]
\centering
\includegraphics[width=\columnwidth]{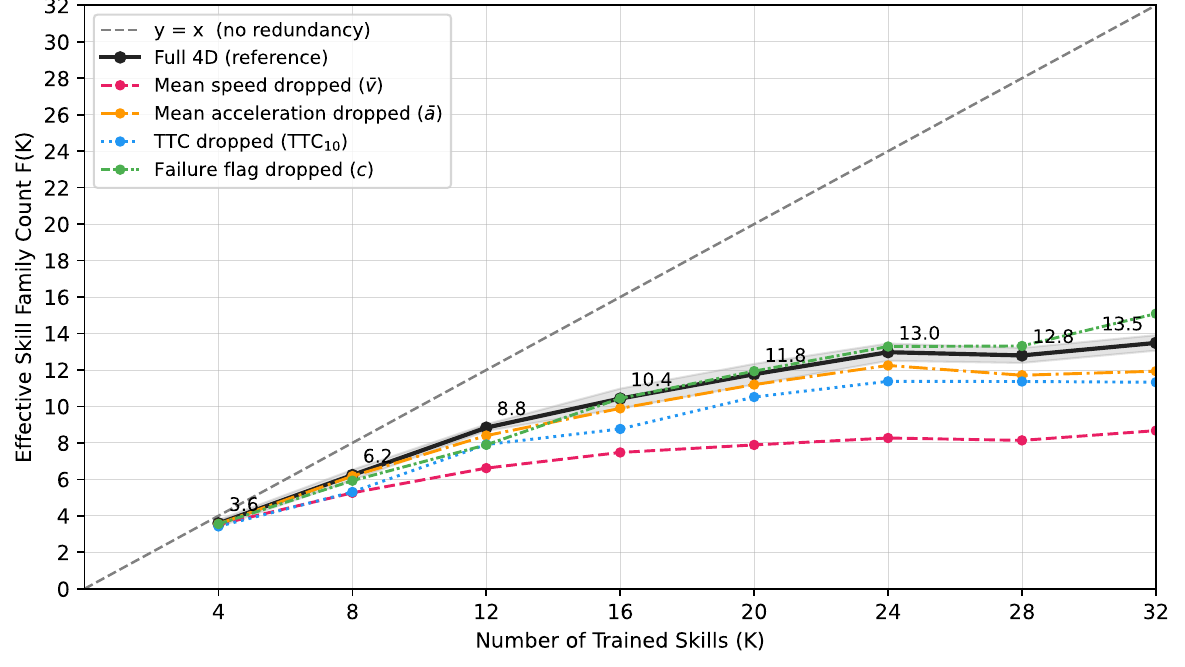}
\caption{Mean family count after removing each behavioral measure in~\eqref{eq:descriptor} in turn, for library sizes $K=4$--$32$. For each of the 100 random divisions described in Section~\ref{saturation}, the threshold is calculated from all four measures using the threshold multiplier $\lambda=2.5$ in~\eqref{eq:tau_threshold}. This same threshold is used for every version of the descriptor. Counts are averaged over the 100 divisions and then over ten independently trained libraries per $K$.}
\label{fig:descriptor_ablation}
\end{figure}

For each library, $\Delta F$ measures how removing one behavioral measure changes the mean family count. We calculate it by subtracting the mean count using all four measures from the mean count with that measure removed. Fig.~\ref{fig:descriptor_ablation} compares these counts. Table~\ref{tab:descriptor_ablation} reports the average magnitude of the change, $|\Delta F|$, across the 80 libraries and the number of libraries whose family count changes.

\begin{table}[H]
\centering
\caption{Changes in behavioral family counts after removing
one descriptor component.}
\label{tab:descriptor_ablation}
\footnotesize
\begin{tabular}{lcc}
\toprule
\textbf{Dropped descriptor} &
\textbf{Mean $|\Delta F|$} &
\textbf{Affected} \\
\midrule
Mean speed ($\bar{v}$) & 3.04 & 76/80 (95.0\%) \\
TTC ($\mathrm{TTC}_{10}$) & 1.31 & 79/80 (98.8\%) \\
Failure flag ($c$) & 1.04 & 77/80 (96.3\%) \\
Mean acceleration ($\bar{a}$) & 0.68 & 76/80 (95.0\%) \\
\bottomrule
\end{tabular}
\end{table}

As shown in Fig.~\ref{fig:descriptor_ablation}, most versions with one behavioral measure removed show limited growth over $K=24$--$32$. Removing the failure flag $c$ (green curve) increases the mean family count from 13.29 at $K=24$ to 15.09 at $K=32$, showing that growth over this range is greater when failure information is excluded. Across all 80 libraries, mean speed has the largest mean absolute effect on the family count (3.04 families), while mean acceleration has the smallest (0.68 families), as reported in Table~\ref{tab:descriptor_ablation}. These results show that the estimated counts and apparent onset of saturation depend on which aspects of driving behavior the descriptors capture.

\subsection{Skill-Based Hierarchical Reinforcement Learning Performance}
\label{sec:hrl_results}

Using the training setup in Section~\ref{sec:hrl_configuration}, we compare two hierarchical reinforcement learning (HRL) agents. HRL-all can select any skill in the library. HRL-representative instead selects from a smaller library containing one representative from each behavioral family. We evaluate both agents at skill counts $K\in\{4,8,12,16,20,24,28,32\}$. We use the full training budget to compare how task performance develops over training. Stopping early may prevent us from observing later changes in task performance.

Performance is measured by the finish rate, which is calculated as the fraction of evaluation episodes in which the ego vehicle reaches the end of the road segment, as defined in Section~\ref{sec:scenario}. Episodes that reach the time limit without finishing are counted as unsuccessful. During training, each agent is evaluated approximately every 2000 nominal environment steps on 10 episodes in a separate evaluation environment using its greedy policy. For the learning curves and final performance summaries, finish rates are smoothed by averaging the four most recent evaluation points. For each skill library, we average results over five HRL training seeds and then report the mean and standard error across ten independently trained skill libraries per $K$. The baseline is trained with ten seeds, and the same results are used for every library size.

\begin{figure}[!t]
\centering
\begin{subfigure}{\columnwidth}
\centering
\includegraphics[width=\columnwidth]{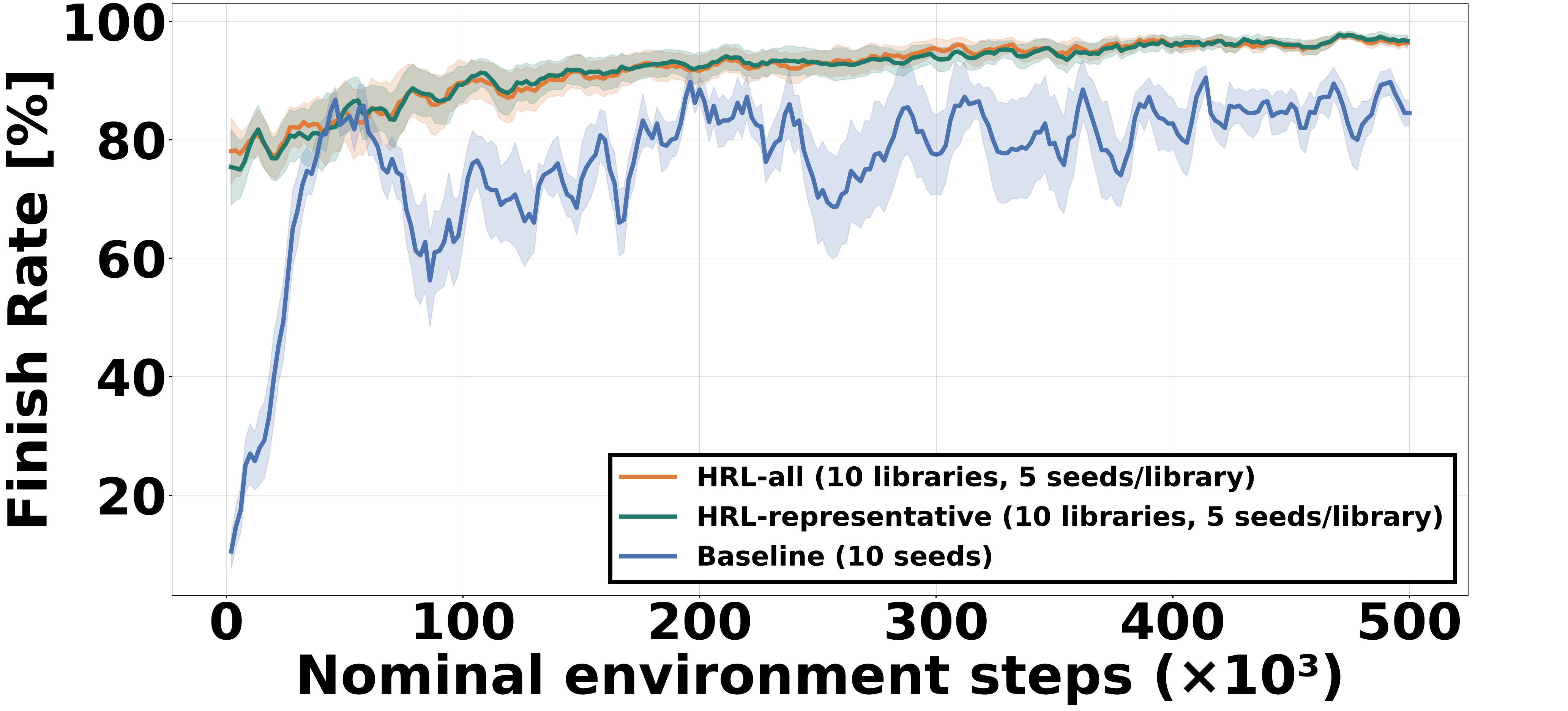}
\caption{$K=4$}
\end{subfigure}
\begin{subfigure}{\columnwidth}
\centering
\includegraphics[width=\columnwidth]{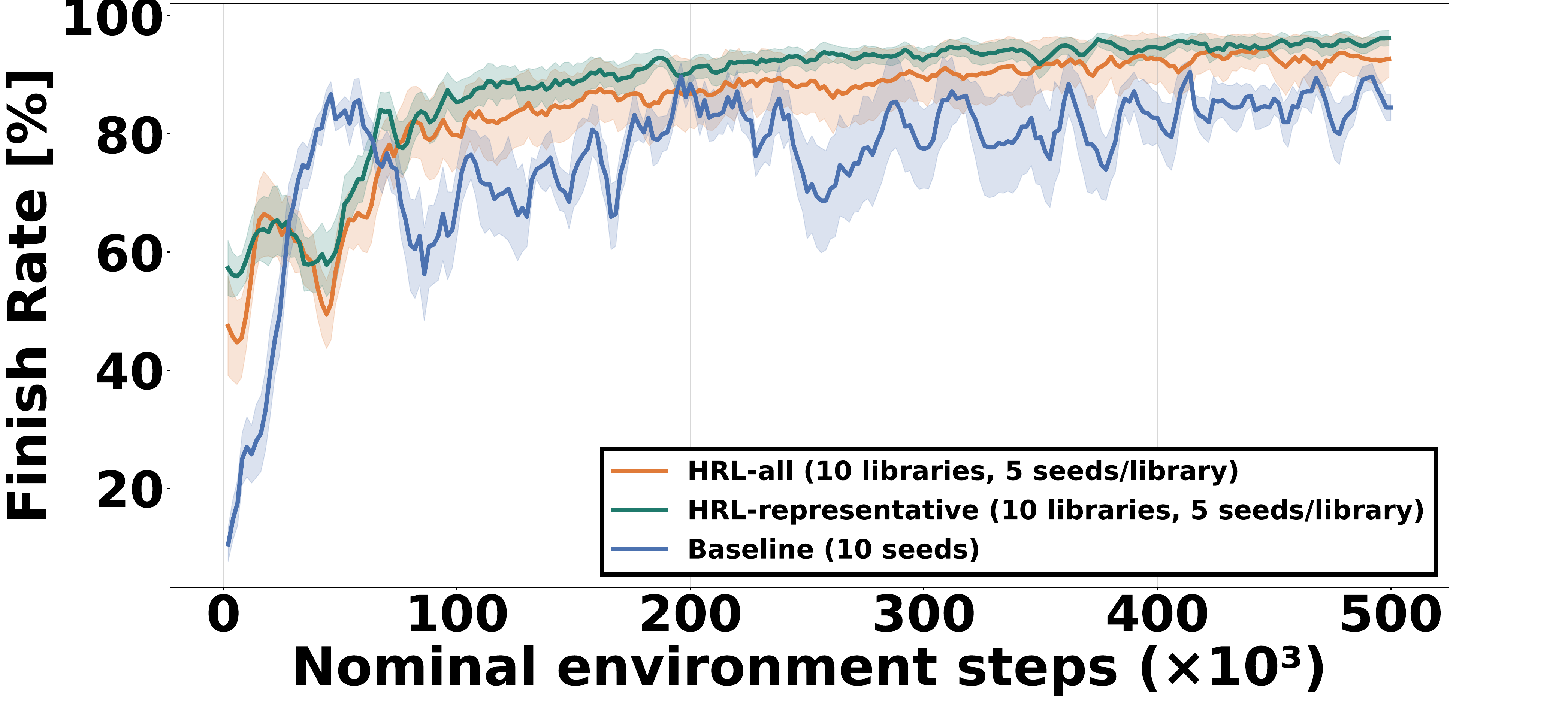}
\caption{$K=16$}
\end{subfigure}
\begin{subfigure}{\columnwidth}
\centering
\includegraphics[width=\columnwidth]{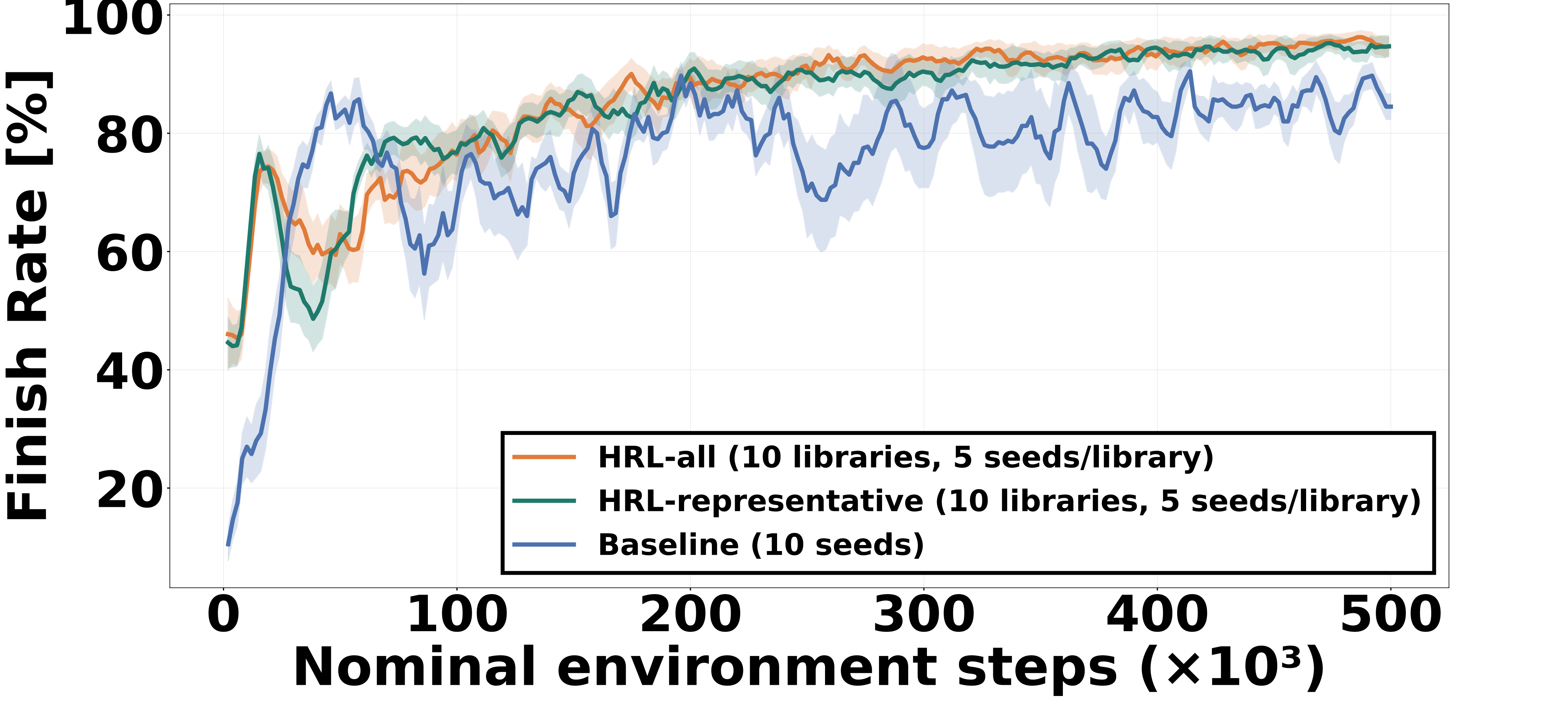}
\caption{$K=32$}
\end{subfigure}
\caption{Task finish-rate learning curves for HRL-all, HRL-representative, and the non-hierarchical baseline agent. Both HRL agents use the same ten independently trained skill libraries per $K$, with five HRL training seeds per library. The baseline agent uses ten training seeds. Shaded regions show one standard error of the mean (SEM) above and below the mean, computed across skill libraries for HRL and across training seeds for the baseline agent. Final finish rates are reported in Table~\ref{tab:hrl_final_performance}.}
\label{fig:hrl_curves}
\end{figure}

Fig.~\ref{fig:hrl_curves} compares HRL-all, HRL-representative, and the baseline agent for $K=4,16,32$. The horizontal axis reports the nominal number of environment steps. For HRL, this is calculated as 16 times the number of high-level decisions, regardless of whether an episode ends before a skill completes all 16 steps. The actual number of environment interactions can therefore be lower than the nominal count. At $K=16$, the representative-library curve generally lies above the full-library curve during training.

\begin{table}[H]
\centering
\caption{Final task finish rate (\%, mean $\pm$ SEM). Each skill-based result averages five HRL training seeds within each library, followed by aggregation across ten independently trained libraries per $K$.}
\label{tab:hrl_final_performance}
\begin{tabular}{ccc}
\toprule
$K$ & HRL-all & HRL-representative \\
\midrule
4 & $96.4 \pm 1.0$ & $96.7 \pm 1.0$ \\
8 & $90.9 \pm 6.3$ & $93.2 \pm 4.3$ \\
12 & $95.7 \pm 1.4$ & $95.9 \pm 1.2$ \\
16 & $92.7 \pm 3.1$ & $96.2 \pm 1.3$ \\
20 & $97.4 \pm 0.8$ & $94.6 \pm 2.9$ \\
24 & $94.2 \pm 2.6$ & $97.8 \pm 0.7$ \\
28 & $95.8 \pm 1.2$ & $95.1 \pm 1.0$ \\
32 & $94.7 \pm 1.6$ & $94.7 \pm 1.8$ \\
\bottomrule
\end{tabular}
\end{table}

Table~\ref{tab:hrl_final_performance} summarizes final performance after training on the merging task. Each agent uses the nominal training budget of 500,000 environment steps described in Section~\ref{sec:hrl_configuration}. We keep this budget fixed to compare the agents over the same nominal training period and observe later changes in performance. At every evaluated $K$, both HRL configurations exceed the baseline mean finish rate of $84.5\pm2.2\%$. Even at $K=4$, their mean finish rates are $96.4\pm1.0\%$ and $96.7\pm1.0\%$, respectively. At $K=20$, HRL-representative reaches $94.6\pm2.9\%$, compared with $97.4\pm0.8\%$ for HRL-all. Representative libraries reach $97.8\pm0.7\%$ at $K=24$ and $95.1\pm1.0\%$ at $K=28$, while reducing the high-level action space. At $K=32$, HRL-representative reaches $94.7\pm1.8\%$, compared with $94.7\pm1.6\%$ for HRL-all. Thus, increasing the nominal number of skills does not consistently improve downstream performance.

\FloatBarrier
\section{Discussion and Conclusion}
We presented a post-training method for assessing behavioral redundancy and identifying diminishing gains in diversity with increasing skill-library size. The method compares distributions of rollout descriptors using MMD and groups skills into behavioral families using a threshold determined from within-skill rollout variability. The number of families is therefore an outcome of the analysis rather than a predefined cluster count.

In the traffic scenario, the average family count increased from 12.98 to 13.48 as library size grew from 24 to 32 skills. This demonstrates diminishing growth in behavioral diversity. This trend persisted across different clustering thresholds and when common normalization parameters and MMD kernel bandwidth were used across libraries. The family counts and saturation levels depend on the chosen descriptors and threshold, rather than representing an intrinsic limit on possible behaviors.

Retaining one representative skill per family yielded smaller libraries with high task completion rates, without modifying the retained skills. Separately, independently trained four-skill libraries achieved a mean task completion rate of 96.4\% . These results complement the paper’s central contribution: quantifying how behavioral family count changes with library size, with the family count determined by rollout comparisons rather than prescribed in advance. This analysis identifies diminishing gains in measured behavioral diversity, while the representative library experiments assess the consequences of removing skills without relearning them. Together, they provide a quantitative assessment of what larger libraries add in behavioral diversity and what smaller representative libraries retain in task performance.


\begin{thebibliography}{99}

\bibitem{gu2023safari}
Z. Gu, L. Gao, H. Ma, S. E. Li, S. Zheng, W. Jing, and J. Chen,
``Safe-State Enhancement Method for Autonomous Driving via Direct Hierarchical Reinforcement Learning,''
\emph{IEEE Trans. Intell. Transp. Syst.}, vol. 24, no. 9, pp. 9966--9983, 2023.

\bibitem{naveed2021trajectory}
K. B. Naveed, Z. Qiao, and J. M. Dolan,
``Trajectory Planning for Autonomous Vehicles Using Hierarchical Reinforcement Learning,''
in \emph{Proc. IEEE Intelligent Transportation Systems Conference (ITSC)}, 2021, pp. 601--606.

\bibitem{mao2024unsupervised}
Z. Mao, Y. Liu, and X. Qu,
``Integrating big data analytics in autonomous driving: An unsupervised hierarchical reinforcement learning approach,''
\textit{Transp. Res. Part C Emerg. Technol.}, vol. 162, Art. no. 104606, 2024, doi: 10.1016/j.trc.2024.104606.

\bibitem{xin2023cost}
J. Xin, J. Zeng, Y. Cong, W. Jiang, and S. Pu,
``Cooperation Skill Motivated Reinforcement Learning for Traffic Signal Control,''
in \textit{Proceedings of the International Joint Conference on Neural Networks (IJCNN)}, 2023, pp. 1--9.

\bibitem{gurses2024}
Y. Gurses, K. Buyukdemirci, and Y. Yildiz,
``Developing driving strategies efficiently: A skill-based hierarchical reinforcement learning approach,''
\textit{IEEE Control Syst. Lett.}, vol. 8, pp. 121--126, 2024.

\bibitem{eysenbach2018}
B. Eysenbach, A. Gupta, J. Ibarz, and S. Levine,
``Diversity is all you need: Learning skills without a reward function,''
in \textit{International Conference on Learning Representations}, 2019.

\bibitem{qing2024reskill}
S. Qing and F. Zhu,
``Refine to the essence: Less-redundant skill learning via diversity clustering,''
\textit{Engineering Applications of Artificial Intelligence},
vol. 133, Art. no. 107981, 2024.

\bibitem{lee2023shared}
S.-H. Lee and S.-W. Seo,
``Unsupervised skill discovery for learning shared structures across changing environments,''
in \textit{Proceedings of the 40th International Conference on Machine Learning},
vol. 202, 2023, pp. 19185--19199.

\bibitem{dave2025husd}
V. Dave and E. Rueckert,
``Skill disentanglement in reproducing kernel Hilbert space,''
in \textit{Proceedings of the AAAI Conference on Artificial Intelligence},
vol. 39, no. 15, 2025, pp. 16153--16162.

\bibitem{gretton2012mmd}
A. Gretton, K. M. Borgwardt, M. J. Rasch, B. Sch{\"o}lkopf, and A. Smola,
``A kernel two-sample test,''
\textit{J. Mach. Learn. Res.}, vol. 13, no. 25, pp. 723--773, 2012.

\end{thebibliography}
\end{document}